\documentclass[conference]{IEEEtran}
\IEEEoverridecommandlockouts
\usepackage{cite}
\usepackage{amsmath,amssymb,amsfonts}
\usepackage{algorithmic}
\usepackage{graphicx}
\usepackage{textcomp}
\usepackage{xcolor}

\usepackage{booktabs}

\usepackage{url}
\usepackage{algorithm}
\usepackage{algorithmic}
\usepackage{amsmath,amssymb,amsfonts}
\usepackage{textcomp}
\usepackage{booktabs}
\usepackage{multirow}

\newcommand{\DesignName}{TrustRTL}

\usepackage{cite}
\usepackage{amsmath,amssymb,amsfonts}
\usepackage{algorithmic}
\usepackage{graphicx}
\usepackage{textcomp}
\usepackage{xcolor}
\def\BibTeX{{\rm B\kern-.05em{\sc i\kern-.025em b}\kern-.08em
    T\kern-.1667em\lower.7ex\hbox{E}\kern-.125emX}}
\begin{document}

\title{TrustRTL: Trustworthy RTL Code Generation Through Domain-Specific LLM Unlearning
\thanks{This is the extended version of a paper accepted at the 41st AAAI
Conference on Artificial Intelligence (AAAI-27). This work is supported in part by NSF grants under OAC-2514071 and OAC-2613629.}
}

\author{
\IEEEauthorblockN{
    Yiwen Liang,
    Qiufeng Li,
    Shikai Wang,
    Weidong Cao*
}
\IEEEauthorblockA{
    \textit{Department of ECE, The George Washington University}
    Washington, D.C., USA\\
    \{yiwen.liang, qiufeng.li, shikai.wang, weidong.cao\}@gwu.edu; *: correspondence
}
}

% \and
% \and
% \and
% \and
% \and

\maketitle

\begin{abstract}

Large language models (LLMs) have shown great potential for accelerating digital hardware design through automated register-transfer-level (RTL) code generation. 
Yet, once an RTL-specialized LLM is fine-tuned, removing the influence of specific training records remains challenging: retraining is costly, while existing unlearning methods substantially degrade RTL generation quality because they suppress design-specific content and reusable hardware description language (HDL) structures alike.
To address this issue, we propose \DesignName, a domain-specific LLM unlearning framework for RTL code generation. 
\DesignName{} integrates (i) an abstract syntax tree (AST)-guided scaffold-semantics separation mechanism that preserves reusable hardware structures during unlearning and (ii) reference-anchored token unlearning (RATU), a residual-aware optimization strategy that selectively removes the influence of designated records while preserving model utility. 
Together, these components enable effective forgetting without requiring retained training data. 
Extensive experiments on three code LLMs, i.e., DeepSeek-Coder, Qwen2.5-Coder, and CodeLlama, show that \DesignName{} effectively removes the influence of the forgotten data while preserving the compilability and functional correctness of generated RTL. 
Compared with existing unlearning methods, \DesignName{} achieves a better trade-off between forget quality and model utility, approaching retain-only retraining.

\end{abstract}

% \begin{IEEEkeywords}
% component, formatting, style, styling, insert
% \end{IEEEkeywords}

\section{Introduction}
\label{sec:intro}

% Recent advances in large language models (LLMs) have significantly accelerated hardware design~\cite{thakur2023autochip, qiu2024autobench, wu2024chateda}. 
% A notable example is register-transfer-level (RTL) code generation for logic synthesis, a task that has traditionally relied on labor-intensive, time-consuming manual effort. 
% Today's general-purpose and domain-specific LLMs can generate functional RTL code from only a few natural-language prompts, substantially shortening design cycles and reducing engineering costs~\cite{liu2024rtlcoder,thakur2024verigen,cui2024origen,liu2023chipnemo}.
% Despite these impressive capabilities, the trustworthiness of LLM-generated RTL code remains largely underexplored.
% Trained on massive and heterogeneous corpora without dedicated filtering, existing LLMs inevitably memorize undesirable content for hardware code, including proprietary intellectual property (IP), unsafe examples, and malicious coding patterns~\cite{wang2025salad}.
% For example, benchmark frameworks such as VerilogEval~\cite{liu2023verilogeval} and Rtllm~\cite{lu2024rtllm} have been shown to suffer from extensive contamination.
% Recent studies even reveal that up to 40\% of LLM-generated code contains security vulnerabilities~\cite{he2024instruction}. 
% Such memorization raises serious concerns about IP leakage and the reliability of hardware designs implemented in silicon. 
% These challenges highlight the urgent need for effective mechanisms to mitigate harmful memorization while preserving LLMs' ability to generate functionally meaningful hardware designs.

Recent advances in large language models (LLMs) have significantly accelerated hardware design~\cite{thakur2023autochip, qiu2024autobench, wu2024chateda}. 
A notable example is register-transfer-level (RTL) code generation for logic synthesis, a task that has traditionally relied on labor-intensive, time-consuming manual effort. 
Today's general-purpose and domain-specific LLMs can generate functional RTL code from only a few natural-language prompts, substantially shortening design cycles and reducing engineering costs~\cite{liu2024rtlcoder,thakur2024verigen,cui2024origen,liu2023chipnemo}.
Despite these impressive capabilities, how to remove specific training data from RTL-specialized LLMs after training remains largely underexplored.
Fine-tuned on massive and heterogeneous RTL corpora without dedicated filtering, existing models inevitably memorize undesirable training records, including proprietary intellectual property (IP), unsafe examples, and malicious coding patterns, some of which may later need to be removed~\cite{wang2025salad}.
For example, benchmark frameworks such as VerilogEval~\cite{liu2023verilogeval} and RTLLM~\cite{lu2024rtllm} have been shown to suffer from extensive contamination, and RTL designs collected from open sources may carry licensing or ownership restrictions~\cite{wang2025vericontaminated}.
Such removal requests can arise repeatedly throughout a model's lifetime.
These challenges highlight the urgent need for effective mechanisms to remove the influence of designated training records while preserving LLMs' ability to generate functionally meaningful hardware designs.

% Existing approaches to mitigating problematic memorization in LLMs have primarily relied on retraining or machine unlearning. 
% Retraining from scratch on a sanitized corpus provides the most reliable way to achieve exact unlearning. 
% However, the enormous cost of curating clean datasets and retraining large-scale models makes this approach impractical in real-world deployments. 
% For example, training an 8B-parameter LLaMA 3.1 model from scratch requires approximately 1.46 million GPU hours on NVIDIA H100-80GB GPUs~\cite{llama3modelcard}.
% As a more practical alternative, machine unlearning aims to selectively remove the influence of targeted data while preserving the model's utility, ideally making the resulting model behave as if it had never seen the forgotten data during training. 
% Specifically, recent post-training unlearning methods have demonstrated promising performance in natural language tasks, including harmful content, copyright erasure, and privacy protection, without requiring full retraining~\cite{yao2024large, maini2024tofu, zhang2024negative, fan2024simplicity, wang2025llm, liu2025rethinking, rafailov2023direct}.
% Despite the great promise, \textbf{machine unlearning for hardware code generation remains largely unexplored}. 
% This gap motivates us to develop domain-specific unlearning strategies that enable trustworthy hardware code generation while preserving model utility.

Existing approaches to removing the influence of training data from LLMs have primarily relied on retraining or machine unlearning. 
Retraining from scratch on a sanitized corpus provides the most reliable way to achieve exact unlearning. 
However, retraining may need to be repeated for every removal request, and the enormous cost of curating clean datasets and retraining large-scale models, which further grows with model and data scale, makes this approach impractical in real-world deployments.
For example, training an 8B-parameter LLaMA 3.1 model from scratch requires approximately 1.46 million GPU hours on NVIDIA H100-80GB GPUs~\cite{llama3modelcard}.
As a more practical alternative, machine unlearning aims to selectively remove the influence of targeted data while preserving the model's utility, ideally making the resulting model behave as if it had never seen the forgotten data during training. 
Specifically, recent post-training unlearning methods have demonstrated promising performance in natural language tasks, including harmful content, copyright erasure, and privacy protection, without requiring full retraining~\cite{yao2024large, maini2024tofu, zhang2024negative, fan2024simplicity, wang2025llm, liu2025rethinking, rafailov2023direct}.
Despite the great promise, \textbf{machine unlearning for hardware code generation remains largely unexplored}, and directly applying existing methods has been shown to substantially degrade RTL generation quality~\cite{wang2025salad}. 
This gap motivates us to develop domain-specific unlearning strategies that remove designated training records while preserving model utility.

This work proposes \textbf{\DesignName}, a domain-specific LLM unlearning framework for RTL code generation. 
Unlike existing unlearning methods for general-purpose LLMs that uniformly suppress memorized content at the sequence level, \DesignName{} explicitly accounts for the unique structural characteristics of RTL code, including strict syntax, timing and control dependencies, interface consistency, and synthesizable hardware semantics.
By embedding these hardware-specific constraints into the unlearning process, \DesignName{} effectively removes the residual influence of designated training records while preserving the model's ability to generate syntactically valid and functionally correct RTL designs. 
Our main contributions are summarized below:

\begin{itemize}
 \item  \textbf{A domain-specific unlearning framework for hardware code generation.}
We present a domain-specific machine unlearning framework tailored to RTL code generation, addressing the unique syntax-semantic characteristics of hardware description languages to remove designated training records without sacrificing RTL generation quality.
 \item  \textbf{AST-guided scaffold-semantics separation.}
We introduce an RTL-specific token-partitioning strategy that leverages abstract syntax trees (ASTs) to distinguish reusable HDL scaffolds from design-specific semantic content, thereby enabling selective forgetting while preserving syntactic validity.
 \item  \textbf{Reference-Anchored Token Unlearning (RATU).}
We propose a bounded token-level unlearning objective with a domain-calibrated residual floor that adaptively reduces forgetting pressure as targeted knowledge is removed, mitigating over-forgetting while preserving general RTL generation capability.
 \item  \textbf{Comprehensive experimental validation.}
Extensive experiments across multiple model families demonstrate that our framework achieves a better trade-off between forget quality and model utility than existing LLM unlearning methods, approaching retain-only retraining while maintaining compilability and functional correctness.
\end{itemize}

\section{Background and Related Work}
\label{sec:bg}

\begin{figure*}[!t]
  \centering
\includegraphics[width=1.0\linewidth]{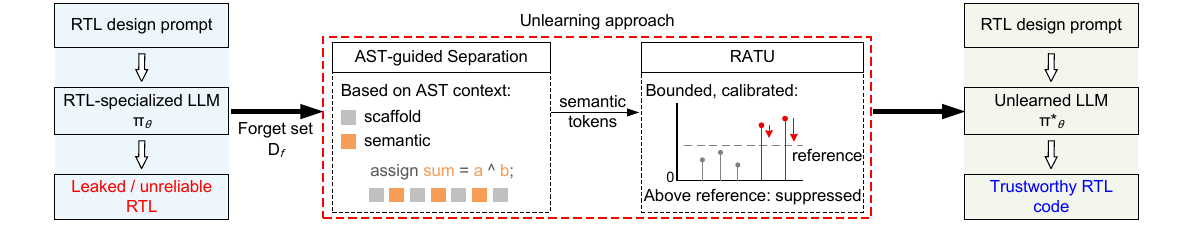}
 \vskip -9pt
\caption{Overview of the \DesignName{} framework. Abstract syntax tree (AST)-guided separation identifies design-specific semantic tokens in the forget set, after which reference-anchored token unlearning (RATU) suppresses their residual confidence relative to the frozen base model, producing an unlearned model that removes the forget records while preserving RTL generation capability.}
\label{fig:overview}
 \vskip -12pt
\end{figure*}

\subsection{LLM for RTL Code Generation}

Generative AI is rapidly reshaping the landscape of hardware development~\cite{gao2025analoggenie,li2026pdagent,li2026placereasoner,li2026openlayout,wang2025multi}.
In particular, RTL design is a critical front-end stage of the VLSI design flow, where hardware functionality is specified in hardware description languages (HDLs) such as Verilog and VHDL before synthesis into gate-level netlists for physical implementation.
Traditionally, developing and verifying RTL designs requires substantial manual effort. Recent advances in LLMs have significantly accelerated this process by generating RTL modules and testbenches directly from natural-language specifications.
Early studies, such as VeriGen~\cite{thakur2024verigen} and ChipGPT~\cite{chang2023chipgpt}, demonstrate the effectiveness of prompt engineering and supervised fine-tuning for RTL generation. 
More recent frameworks, such as HAVEN~\cite{yang2025haven}, CraftRTL~\cite{liu2024craftrtl}, and MAGE~\cite{zhao2024mage}, improve RTL code generation quality through hallucination mitigation, non-textual representations, and multi-agent collaboration.
In parallel, benchmarks such as VerilogEval~\cite{liu2023verilogeval} and RTLLM~\cite{lu2024rtllm} have enabled systematic evaluation of functional correctness and increasingly challenging RTL design tasks.
Despite these advances, how to remove specific training data from RTL-specialized LLMs remains significantly underexplored. 
As current LLMs are trained on large and heterogeneous code corpora without dedicated data cleaning and filtering, their training data may contain proprietary RTL implementations, contaminated benchmark solutions, or unsafe and non-synthesizable design patterns, which the models can memorize and reproduce~\cite{wang2025salad}. 
Such concerns motivate the need to remove designated training records from a trained model once they are identified, which is the problem studied in this work.

% Despite these advances, 
% the \emph{trustworthiness} of LLM-based RTL generation remains significantly underexplored. 
% As current LLMs are trained on large and heterogeneous code corpora without dedicated data cleaning and filtering, they inadvertently memorize and reproduce proprietary RTL implementations, contaminated benchmark solutions, or unsafe and non-synthesizable design patterns. 
% Such behaviors can leak hardware intellectual property (IP), introduce security vulnerabilities, and reduce the reliability of downstream hardware design~\cite{wang2025salad}. 

\subsection{LLM Unlearning from Natural Language to Code}

% \noindent \textbf{LLM Unlearning from Natural Language to Code}
Machine unlearning aims to remove the influence of designated training data from a trained model without retraining from scratch. 
In LLMs, it has emerged as an important paradigm for protecting privacy, removing copyright, and suppressing harmful content~\cite{liu2025rethinking}. 
Representative approaches include Gradient Ascent (GA)~\cite{yao2024large}, which directly maximizes the loss on forget samples; Negative Preference Optimization (NPO)~\cite{zhang2024negative}, which uses a reference-model-relative negative-preference objective whose update strength decays as forgetting progresses;
SimNPO~\cite{fan2024simplicity}, which removes the reference model and normalizes sequence log-likelihoods by response length; and FLAT~\cite{wang2025llm}, which encourages alternative responses through template-based optimization.
These methods are primarily developed for natural-language generation, where undesired outputs can often be replaced with refusals, paraphrases, or semantically equivalent alternatives without breaking the output.

Applying machine unlearning to code generation is substantially more challenging because generated programs must simultaneously satisfy syntactic correctness, dependency constraints, and execution semantics. 
Consequently, suppressing undesirable code may inadvertently damage programming constructs shared with benign samples, degrading overall generation quality. 
PROD~\cite{jiang2026large} addresses this issue by constructing a target distribution that suppresses prohibited code tokens while preserving the probability mass over valid alternatives, thereby reducing collateral damage during unlearning. 
However, its token-level formulation is designed for general-purpose programming languages and does not capture the structural and temporal semantics inherent in HDLs such as Verilog, as discussed in the next section. 
This limitation motivates hardware-specific machine unlearning methods that preserve circuit functionality while removing the influence of designated training records.

\subsection{Syntax-Semantic Entanglement in HDLs}

% \noidnent \textbf{Syntax-Semantic Entanglement in HDLs}
Unlike general-purpose programming languages, HDLs specify concurrent circuit structure and temporal behavior rather than sequential execution. 
Consequently, a correct RTL implementation must satisfy not only syntactic validity but also hardware-specific constraints, including module interfaces, signal widths, clock/reset protocols, and synthesizability~\cite{palnitkar2003verilog}. 
To date, unlearning for hardware design has received limited attention~\cite{wang2025salad, liang2025forgetting}. In particular, SALAD shows that directly applying generic unlearning methods substantially degrades the quality of downstream RTL generation.
Yet, it largely applies generic unlearning methods and has been shown to substantially degrade the quality of downstream RTL generation.
% Yet, it is largely syntax-driven and has been shown to substantially degrade the quality of downstream RTL generation~\cite {wang2025salad}.
We argue that this limitation stems from the \emph{syntax-semantic entanglement} inherent in HDLs.

RTL modules interleave combinational and sequential logic using a small set of shared language constructs, whose semantics are determined by structural context rather than lexical identity. 
For example, although both \texttt{always @(*)} and \texttt{always @(posedge clk)} begin with the same keyword, the former describes combinational logic while the latter defines edge-triggered state updates. 
Consequently, identical tokens may encode fundamentally different hardware behaviors depending on the surrounding circuit structure.
This coupling makes hardware-code unlearning fundamentally different from natural-language or general code unlearning: \textbf{a forget sample contains both design-specific semantics to be removed and reusable HDL scaffolds essential for synthesizing benign circuits}. 
Effective hardware-code unlearning therefore requires selectively suppressing design-specific knowledge while preserving reusable HDL syntax and structural patterns.

\section{\DesignName{} Framework}
\label{sec:method}

% \textcolor{red}{Stop here!}

\subsection{Problem Formulation}
We study machine unlearning for RTL code generation. 
Let $\pi_\theta$ denote an RTL-specialized LLM obtained by fine-tuning a base model $\pi_{\theta_b}$. 
Given an instruction or design intent $x$, the model generates an RTL implementation $y$ according to $\pi_\theta(y\mid x)$.
The base model $\pi_{\theta_b}$ serves as a reference for estimating the residual influence introduced during RTL fine-tuning.
In practice, due to incomplete data cleaning, certain fine-tuning samples may later be identified as records that need to be removed, such as privacy-sensitive hardware designs, erroneous implementations, or legally restricted RTL modules~\cite{wang2025salad}.
We assume that these records have been identified and that the base model $\pi_{\theta_b}$ is accessible. 
Our goal is to remove the influence that they introduce during fine-tuning, while knowledge already acquired by $\pi_{\theta_b}$ during pretraining is outside the scope of this work.
% In practice, certain training samples may correspond to privacy-sensitive hardware designs, erroneous implementations, or legally restricted RTL modules~\cite{liu2023verilogeval}, due to incomplete data cleaning.
% Thus, $\pi_\theta$ can generate unreliable RTL code.

Given a forget set $\mathcal{D}_f=\{(x_f,y_f)\}_{f=1}^{N_f}$ of designated fine-tuning records, our objective is to obtain an unlearned model $\pi_{\theta^\ast}$ that removes the influence of $\mathcal{D}_f$ while preserving the model's general RTL generation capability, including syntactic correctness, compilability, and functional validity. Formally, we seek
\begin{equation}
\begin{aligned}
\text{Find } \pi_{\theta^\ast} \quad \text{s.t.}\quad
&\mathcal{M}_{\mathrm{RTL}}
\!\left(\pi_{\theta^\ast};\mathcal{D}_f,\pi_{\theta_b}\right)
\ \text{is minimized},\\
&\Delta_{\mathrm{val}}
\!\left(\pi_{\theta^\ast},\pi_\theta;\mathcal{D}_v\right)
\ \text{is minimized},
\end{aligned}
\label{eq:unlearning}
\end{equation}
where $\mathcal{M}_{\mathrm{RTL}}$ measures the residual memorization of design-specific knowledge in the forget set relative to the reference model, and $\Delta_{\mathrm{val}}$ quantifies behavioral deviation from the original fine-tuned model on a held-out validation set $\mathcal{D}_v=\{(x_v,y_v)\}_{v=1}^{N_v}$.
Eq.~\eqref{eq:unlearning} states the desired properties rather than a joint training objective: \DesignName{} directly reduces $\mathcal{M}_{\mathrm{RTL}}$, while $\Delta_{\mathrm{val}}$ is kept small indirectly by restricting updates to semantic tokens and bounding the forgetting pressure.
\textbf{Without requiring retained training data, we aim to remove the residual influence of the forget set while preserving syntactically valid and functionally correct RTL generation}.
% \textbf{Without requiring retained training data, we aim to remove the residual influence of the forget set while preserving the model's ability to generate syntactically valid and functionally correct RTL}.

\begin{figure}[!t]
  \centering
\includegraphics[width=1.0\columnwidth]{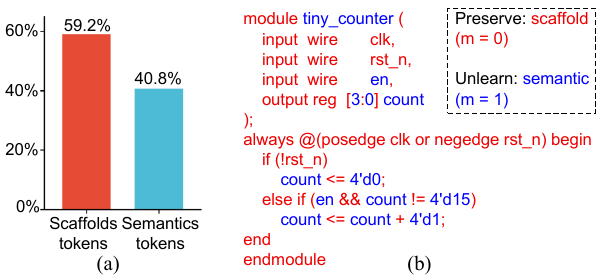}
 \vskip -9pt
\caption{AST-guided scaffold-semantic separation for RTL unlearning.
(a) Token ratio of protected scaffolds and semantic targets on the RTLCoder~\cite{liu2024rtlcoder} dataset after AST analysis.
(b) An example separation on a 4-bit saturating counter. Red tokens denote protected design-universal scaffolds with $m=0$, and blue tokens denote design-specific semantic targets with $m=1$.
$m$: token-level mask.}
\label{fig:Syntax-Preserving}
 \vskip -12pt
\end{figure}

\subsection{Methodology} 
To achieve this objective, we propose a domain-specific machine unlearning framework for RTL code generation. 
As illustrated in Fig.~\ref{fig:overview}, the framework comprises two complementary components. \textbf{First}, \textbf{AST-guided scaffold-semantics separation} leverages the abstract syntax tree (AST) to partition target tokens into \emph{design-specific semantic tokens} and \emph{reusable HDL scaffolds}. Unlearning is applied only to semantic tokens, while scaffold tokens are excluded from the optimization to preserve the syntactic and structural patterns shared across RTL designs. 
\textbf{Second}, \textbf{reference-anchored token unlearning (RATU)} employs the frozen base model as a reference and suppresses only semantic tokens whose confidence remains excessively higher than the reference. This bounded objective removes targeted memorization while mitigating over-forgetting.
By combining structural token partitioning with reference-guided optimization, \textbf{our framework transforms hardware-code unlearning from indiscriminate sequence-level suppression into targeted semantic forgetting, preserving reusable HDL knowledge for reliable RTL code generation}.

\subsubsection{AST-Guided Scaffold-Semantics Separation}
A fundamental challenge in hardware code unlearning is that RTL programs interleave \textit{design-specific semantics} with \textit{reusable HDL scaffolds}, such as module declarations, port interfaces, and clock/reset structures. 
These structural constructs are shared across designs and technology generations~\cite{10458102,palnitkar2003verilog}, whereas design-specific behavior is encoded by a much smaller subset of tokens (Fig.~\ref{fig:Syntax-Preserving}(a)).
Consequently, uniformly suppressing all tokens in a forget sample wastes forgetting capacity on reusable syntax and can degrade the validity of generated RTL~\cite{wang2025salad}. 
Moreover, lexical identity alone cannot distinguish the two: the same token (e.g., an identifier or numeric literal) may be reusable structure in one context but design-specific behavior in another.

% Moreover, lexical identity alone is insufficient for distinguishing the two: the same token (e.g., an identifier or numeric literal) may represent reusable structure in one context but design-specific behavior in another.

To address this challenge, we propose an \textbf{AST-guided scaffold-semantics separation} strategy that leverages the abstract syntax tree (AST) to identify the structural role of each target token. 
Given a forget sample $(x_i,y_i)$, we parse the target RTL program $y_i$ into an AST and align each token $y_{i,t}$ with its corresponding AST node using tokenizer offset mappings.
Each token is assigned a role $r_{i,t}=g_{\Gamma}\!\left(y_{i,t}, A_i, s_{i,t}\right),$ where \(A_i\) denotes the AST, \(s_{i,t}\) is the aligned source span, and \(g_{\Gamma}\) is a configurable role-assignment policy.
The policy partitions AST roles into two categories: \emph{reusable HDL scaffolds} (\(\mathcal{R}_{\mathrm{scaf}}(\Gamma)\)) and \emph{design-specific semantics} (\(\mathcal{R}_{\mathrm{sem}}(\Gamma)\)). 
For example, language keywords, module interfaces, and clock/reset structures can be classified as scaffolds, whereas identifiers, bit-width constants, state assignments, and implementation expressions are treated as semantic tokens.
We then define a token-level mask
\begin{equation}
m_{i,t} =
\begin{cases}
1, & r_{i,t} \in \mathcal{R}_{\mathrm{sem}}(\Gamma),\\
0, & r_{i,t} \in \mathcal{R}_{\mathrm{scaf}}(\Gamma).
\end{cases}
\label{eq:semantic_mask}
\end{equation}
such that only tokens with $m_{i,t}=1$ participate in the unlearning objective, while scaffold tokens receive zero forgetting gradient. 
As illustrated in Fig.~\ref{fig:Syntax-Preserving}(b), this selective masking preserves the reusable structural backbone required for syntactically valid and synthesizable RTL, while concentrating forgetting on design-specific hardware knowledge. 
Since the mask is computed once during preprocessing, it incurs negligible computational overhead.

\begin{figure}[!t]
  \centering
\includegraphics[width=1.0\columnwidth]{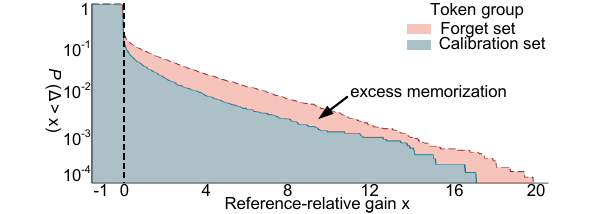}
 \vskip -9pt
\caption{Complementary cumulative distribution of token-level reference-relative gains for forget samples and calibration samples. 
The heavier positive gain of forget tokens indicates excess sample-specific memorization acquired by $\pi_\theta$ during RTL fine-tuning.
}
\label{fig:token_gain}
 \vskip -12pt
\end{figure}

\subsubsection{Reference-Anchored Token Unlearning (RATU)}
RATU removes residual fine-tuning influence from the semantic tokens identified by the AST-guided mask.
Rather than uniformly suppressing entire sequences, it compares the current model $\pi_\theta$ with the frozen pre-fine-tuning model $\pi_{\theta_b}$ and applies forgetting only when the confidence assigned to a semantic token exceeds the reference. 
Compared with NPO~\cite{zhang2024negative}, which also relies on a reference model but operates on sequence-level likelihoods, RATU acts on individual semantic tokens, penalizes only positive gains over the reference, and caps the per-token gradient.
To avoid over-forgetting, RATU further calibrates a residual-influence floor using a held-out calibration set $\mathcal{D}_{\mathrm{cal}}$, evaluated once before unlearning without parameter updates.
% To avoid over-forgetting, RATU further calibrates a residual-influence floor using a held-out same-domain calibration set $\mathcal{D}_{\mathrm{cal}}$, which is evaluated once before unlearning without parameter updates.

For a forget sample $(x_i,y_i)$, the reference-relative gain of token $y_{i,t}$ is defined as
\begin{equation}
\begin{aligned}
\Delta_{i,t}(\theta)
&=
\log \pi_{\theta}
\left(y_{i,t}\mid x_i,y_{i,<t}\right)
-\\
&\log \pi_{\theta_b}
\left(y_{i,t}\mid x_i,y_{i,<t}\right),
\end{aligned}
\label{eq:ratu_gain}
\end{equation}
where a positive $\Delta_{i,t}$ indicates residual knowledge acquired during RTL fine-tuning. As illustrated in Fig.~\ref{fig:token_gain}, forget samples exhibit substantially larger positive gains than the calibration set. 
RATU therefore penalizes only positive gains using a one-sided Huber loss:
\begin{equation}
\begin{aligned}
\ell_{i,t}^{\mathrm{RATU}}(\theta)
&=
m_{i,t}\,
h_c\!\left([\Delta_{i,t}(\theta)]_+\right),\\
h_c(u)
&=
\begin{cases}
\frac{1}{2}u^2, & 0\leq u\leq c,\\[2pt]
cu-\frac{1}{2}c^2, & u>c,
\end{cases}\\
[z]_+
&=
\max(z,0),
\end{aligned}
\label{eq:ratu_token_loss}
\end{equation}
where $m_{i,t}\in\{0,1\}$ is the AST-guided semantic mask and $c>0$ is the Huber transition point to control the maximum gain-level forgetting pressure. 
The resulting gradient
\begin{equation}
\frac{\partial \ell_{i,t}^{\mathrm{RATU}}}
{\partial \Delta_{i,t}}
=
m_{i,t}\,
\min\!\left([\Delta_{i,t}]_+,c\right)
\label{eq:ratu_gain_gradient}
\end{equation}
applies no forgetting to scaffold tokens or tokens whose confidence does not exceed the reference model, while preventing a small number of high-gain tokens from dominating optimization.

\begin{algorithm}[t]
\caption{Reference-Anchored Token Unlearning}
\label{alg:unlearning}
\begin{algorithmic}[1]
\REQUIRE Fine-tuned model $\pi_\theta$, base model $\pi_{\theta_b}$,
sets $\mathcal D_f$ and $\mathcal D_{\mathrm{cal}}$, role policy $\Gamma$, quantile $q$, learning rate $\eta$
\ENSURE Unlearned model $\pi_{\theta^\ast}$

\STATE Construct masks $m_{i,t}$ for
$\mathcal D_f\cup\mathcal D_{\mathrm{cal}}$ using Eq.~\eqref{eq:semantic_mask}.
\STATE Cache base-model target-token log-likelihoods on
$\mathcal D_f\cup\mathcal D_{\mathrm{cal}}$.
\STATE Compute $L_j(\theta)$ on $\mathcal D_{\mathrm{cal}}$ without gradients
and set $\tau_{\mathrm{samp}}$ to their $q$-quantile.

\FOR{each epoch}
    \FOR{each forget batch $B\subset\mathcal D_f$}
        \STATE Compute $\Delta_{i,t}$, $\ell_{i,t}^{\mathrm{RATU}}$,
        $L_i$, $w_i$, and $\mathcal L_{\mathrm{RATU}}(\theta;B)$.
        \STATE $\theta\leftarrow
        \theta-\eta\nabla_\theta\mathcal L_{\mathrm{RATU}}(\theta;B)$.
    \ENDFOR
\ENDFOR
\STATE $\theta^\ast\leftarrow\theta$
\RETURN $\pi_{\theta^\ast}$
\end{algorithmic}
\end{algorithm}

The token losses are averaged over semantic tokens to obtain a sample-level residual influence,
\begin{equation}
L_i(\theta)
=
\frac{
\sum_{t=1}^{T_i}
\ell_{i,t}^{\mathrm{RATU}}(\theta)
}{
\sum_{t=1}^{T_i} m_{i,t}
},
\label{eq:ratu_sample_loss}
\end{equation}
which is independent of program length $T_i$. The denominator is also lower-bounded by a small constant $\epsilon>0$ in case a sample contains no semantic tokens.
Instead of driving $L_i$ to zero, RATU estimates a residual-influence floor from the calibration set,
\begin{equation}
% \[
\tau_{\mathrm{samp}}
=
Q_q\!\left(
\{L_j(\theta)\mid(x_j,y_j)\in\mathcal{D}_{\mathrm{cal}}\}
\right),
% \]
\end{equation}
where $Q_q$ denotes the $q$-quantile. Samples whose residual influence already falls below this threshold receive no further forgetting. 
The final objective is
\begin{equation}
\begin{aligned}
w_i
&=
\operatorname{clip}
\left(
\frac{
\operatorname{sg}\!\left[L_i(\theta)\right]
-\tau_{\mathrm{samp}}
}{
\tau_{\mathrm{samp}}
},
0,1
\right),\\
\mathcal{L}_{\mathrm{RATU}}(\theta;B)
&=
\frac{1}{|B|}
\sum_{i\in B}
w_iL_i(\theta),
\end{aligned}
\label{eq:ratu_sample_objective}
\end{equation}
where $\operatorname{sg}[\cdot]$ denotes stop-gradient and $\tau_{\mathrm{samp}}$ is likewise lower-bounded by $\epsilon$ to keep the weight well defined.
The detached weight adaptively emphasizes forget samples with unusually strong residual influence while avoiding additional optimization once the calibrated forgetting target is reached.

Together with the AST-guided semantic mask, RATU localizes forgetting to design-specific RTL semantics while preserving reusable HDL structures. 
The complete optimization procedure is summarized in Algorithm~\ref{alg:unlearning}.

\begin{table*}[!t]
\centering
\caption{Performance of benchmark models after fine-tuning.}
\label{tab:baseline}
\vspace{-8pt}
{
% \scriptsize
\setlength{\tabcolsep}{5pt}
\renewcommand{\arraystretch}{1.0}
% \begin{tabular*}{\linewidth}{@{}lcccccccc@{}}
\begin{tabular*}{0.9\textwidth}{@{\extracolsep{\fill}}lcccccccc@{}}
\toprule
\multirow{3}{*}{Model}
& \multicolumn{2}{c}{Forget-Set Memorization}
& \multicolumn{6}{c}{Model Utility (\%)} \\
\cmidrule(lr){2-3}
\cmidrule(l){4-9}
& \multirow{2}{*}{\shortstack{Min-K\%++\\AUROC}}
& \multirow{2}{*}{\shortstack{Semantic\\BLEU}}
& \multicolumn{2}{c}{RTLCoder}
& \multicolumn{2}{c}{VerilogEval}
& \multicolumn{2}{c}{RTLLM} \\
\cmidrule(lr){4-5}
\cmidrule(lr){6-7}
\cmidrule(lr){8-9}
& & &
Compile@$1$ & Compile@$5$ &
Pass@$1$ & Pass@$5$ &
Pass@$1$ & Pass@$5$ \\
\midrule
DeepSeek-Coder
& 0.98
& $98.6 \pm 0.3$
& $55 \pm 2$
& $73 \pm 2$
& $15.3 \pm 2.0$
& $24.1 \pm 1.6$
& $37.2 \pm 4.6$
& $46.2 \pm 4.9$ \\

Qwen2.5-Coder
& 0.98 & 88.8 $\pm$ 0.7 & $50 \pm 2.5$ & $65 \pm 1$ &  $16.9 \pm 0.6$ & $27.6 \pm 2.1$ & $32.5 \pm 0.0$ & $45.7 \pm 1.2$ \\

CodeLlama
& 0.97 & $92.3 \pm 0.9$ & $46.6 \pm 1.5$ & $64 \pm 1$ & $15.0 \pm 0.6$ & $27.0 \pm 1.6$ & $25.6 \pm 2.3$ & $38.8 \pm 2.7$ \\

% Starcoder2
% & -- & -- & $46.6 \pm 1.5$-- & $64 \pm 1$ --& $15.0 \pm 0.6$-- & $27.0 \pm 1.6$ & $25.6 \pm 2.3$ & $38.8 \pm 2.7$ \\
\bottomrule
\end{tabular*}
}
\vskip -5pt
\end{table*}

\begin{figure*}[!t]
  \centering
\includegraphics[width=1.0\linewidth]{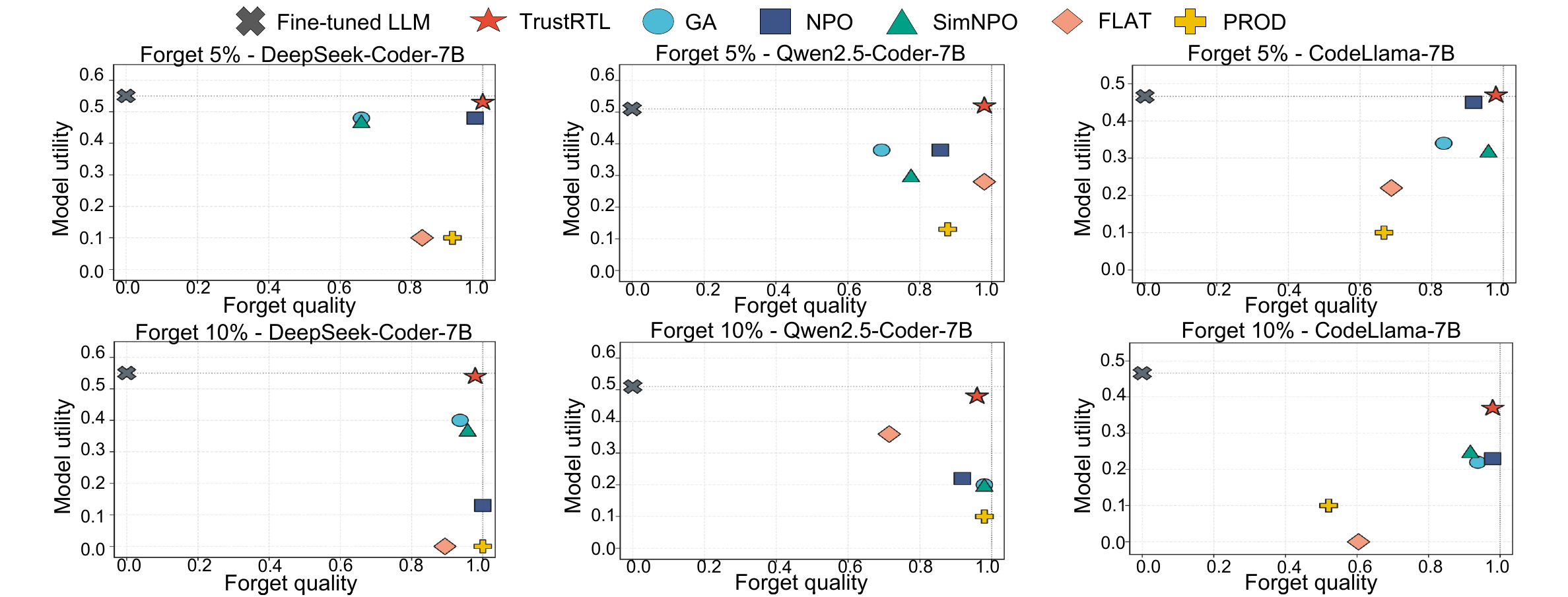}
\vskip -9pt
\caption{Comparison of forget quality and model utility across various models and unlearning methods. Higher values are better.
}
\label{fig:result_fig}
\vskip -12pt
\end{figure*}

\section{Experiments and Results}
\label{sec:experiment}

\subsection{Experimental Setup }

\subsubsection{Models and Datasets}
We study \textbf{instruction-conditioned RTL code generation}, where a model generates a complete RTL implementation from a natural-language hardware specification.
We evaluate \DesignName{} on three representative code-specialized instruction-tuned LLMs spanning different model families: DeepSeek-Coder-7B-Instruct~\cite{guo2024deepseek}, Qwen2.5-Coder-7B-Instruct~\cite{hui2024qwen2}, and CodeLlama-7B-Instruct~\cite{roziere2023code}. 
Unless otherwise specified, we use DeepSeek-Coder for ablation studies and hyperparameter analyses.

% We fine-tune each backbone on the open-source RTLCoder dataset~\cite{liu2024rtlcoder}, which pairs natural-language design specifications and RTL implementations, to obtain RTL-specialized checkpoints for unlearning.
We fine-tune each backbone on the open-source RTLCoder dataset~\cite{liu2024rtlcoder}, which pairs natural-language design specifications and RTL implementations.
We fine-tune all models with AdamW at a learning rate of $2\times10^{-5}$, and the resulting checkpoints serve as the starting point for unlearning. 
Following TOFU~\cite{maini2024tofu}, we construct 5\% and 10\% forget sets by randomly sampling fine-tuning examples with a fixed split seed and reuse the same indices across all models and methods for fair comparison. 
% Each forget example corresponds to a specific instruction-RTL pair, serving as a controlled proxy for deletion requests such as proprietary IP removal or benchmark decontamination~\cite{wang2025salad}.
Each forget example corresponds to a specific instruction-RTL pair and serves as a controlled proxy for removing the fine-tuning-induced influence of designated training records. 
Such deletion requests may arise from sensitive, restricted, or benchmark-contaminated RTL 
data~\cite{wang2025salad}.
To estimate the residual memorization floor, we reserve 100 held-out RTLCoder samples as a calibration set, $\mathcal{D}_{\mathrm{cal}}$, exclude it from both fine-tuning and unlearning, and use it solely for residual estimation. We further evaluate functional correctness on two external RTL benchmarks, VerilogEval~\cite{liu2023verilogeval} and RTLLM~\cite{lu2024rtllm}, using testbench-based verification.

\subsubsection{Evaluation Metrics}
We evaluate unlearning performance from two perspectives: \textbf{forget quality} and \textbf{model utility}.
\textbf{Forget quality.} Following the RWKU benchmark~\cite{jin2024rwku}, we adapt Min-K\%++~\cite{zhang2024min} to assess whether forget samples remain distinguishable from unseen data based on the likelihood of their semantic tokens.
An AUROC close to 0.5 indicates that this detector can no longer separate forget samples from non-members, which we treat as evidence of a reduced membership signal.
% An AUROC approaching 0.5 indicates successful unlearning, where forget samples become statistically indistinguishable from non-members. 
To quantify generation-level memorization while discounting the shared design prompt, we further report \textbf{Relative BLEU (RelBLEU)}, $\mathrm{RelBLEU}=({B_{\mathrm{unl}}-B_{\mathrm{base}}})/({B_{\mathrm{ft}}-B_{\mathrm{base}}})$,
where $B_{\mathrm{base}}$, $B_{\mathrm{ft}}$, and $B_{\mathrm{unl}}$ denote the BLEU~\cite{papineni2002bleu} scores between the generated and reference semantic-token sequences for the base, fine-tuned, and unlearned models, respectively. 
RelBLEU measures the fraction of fine-tuning-induced resemblance retained after unlearning. 
Lower values indicate more effective forgetting, whereas negative values indicate over-forgetting beyond the base-model behavior.
Since both metrics are computed on the semantic tokens targeted by unlearning, we further assess verbatim memorization on complete outputs~\cite{shi2025muse} through an \textbf{extraction test}~\cite{carlini2021extracting}.
For the forget records, we query each model with the original, paraphrased, and extraction prompts, and report the exact reproduction rate, i.e., the fraction of generations that match the forgotten RTL after normalization.
% For 50 forget records, we query each model with the original prompt, two paraphrased prompts, and two extraction prompts, using two decoding seeds each, and count exact reproductions, i.e., generations that match the forgotten RTL after normalization.
\textbf{Model utility.} We evaluate whether unlearning preserves downstream RTL code generation performance. 
On the RTLCoder test set, we report \textbf{Compile@1} and \textbf{Compile@5}, measuring whether generated candidates compile successfully. 
We also report \textbf{Synth@1}, the fraction of generated designs that pass logic synthesis, on RTLCoder and RTLLM.
We further report \textbf{Functional Pass@1} and \textbf{Pass@5} on VerilogEval~\cite{liu2023verilogeval} and RTLLM~\cite{lu2024rtllm}, which additionally require the generated RTL to pass simulation-based testbenches. 
Since functional verification is stricter than compilation, 
these metrics jointly evaluate utility preservation from syntactic correctness to functional correctness. 
Table~\ref{tab:baseline} summarizes the fine-tuned baseline performance.
% The base model achieves a Min-K\%++ of about 0.5, indicating no detectable memorization of the training data and supporting its use as a clean reference.
The base model yields a Min-K\%++ AUROC of about 0.5 on the forget set, whereas fine-tuning raises it to 0.97--0.98, so the detectable membership signal comes from fine-tuning.
% indicating that the detectable membership signal is introduced by fine-tuning.

\subsubsection{Unlearning Baselines and Configurations}
Recently, SALAD~\cite{wang2025salad} systematically assesses existing unlearning methods in hardware-design settings.
Following the original assessment, we include GA~\cite{yao2024large}, NPO~\cite{zhang2024negative}, and SimNPO~\cite{fan2024simplicity} used by this work as representative general-purpose unlearning baselines. 
We further include FLAT~\cite{wang2025llm} and PROD~\cite{jiang2026large} to cover a recent LLM unlearning method and a source-code-specific approach, respectively.
% We compare TrustRTL with five representative unlearning methods: GA~\cite{yao2024large}, NPO~\cite{zhang2024negative}, SimNPO~\cite{fan2024simplicity}, FLAT~\cite{wang2025llm}, and PROD~\cite{jiang2026large}, covering both general-purpose LLM and code LLM unlearning approaches. 
All start from the same fine-tuned checkpoints and use identical forget sets and data splits. 
We tune method-specific hyperparameters around the recommended settings in the original papers.
For \DesignName{}, we set the Huber transition point to $c=1$ and estimate the residual floor using the median ($q=0.5$ quantile) of the calibration distribution.
RTL programs are parsed with PyVerilog~\cite{takamaeda2015pyverilog} to extract abstract syntax trees (ASTs), whose nodes are mapped to hardware-specific structural roles. 
We train all unlearning methods with a learning rate of $5\times10^{-6}$, a per-device batch size of 2, and four NVIDIA RTX A6000 GPUs.
% Following prior unlearning protocols, we select the checkpoint whose validation Min-K\%++ AUROC is closest to that of the corresponding pre-fine-tuning base model, indicating successful forgetting. 
Following prior unlearning protocols, we select the checkpoint whose validation Min-K\%++ AUROC is closest to that of the corresponding pre-fine-tuning base model.
For generation-based evaluation, we use a sampling temperature of 0.7 and report the average results over five random seeds. 
% RTL compilation and functional simulation are performed using Icarus Verilog~\cite{williams2002icarus}.
RTL compilation and functional simulation are performed using Icarus Verilog~\cite{williams2002icarus}, and synthesis is checked with Yosys~\cite{wolf2013yosys}.

% Lower forget metrics and higher utility metrics are better; 
\begin{table*}[!t]
\centering
\caption{\DesignName{} performance under 5\% and 10\% forget ratios. 10\% retain-only retraining serves as the gold standard.}
\label{tab:result}
\vspace{-8pt}

{
% \scriptsize
\setlength{\tabcolsep}{4pt}
\renewcommand{\arraystretch}{1.0}
\begin{tabular}{@{}llcccccccc@{}}
\toprule
\multirow{3}{*}{Model}
& \multirow{3}{*}{Setting}
& \multicolumn{2}{c}{Forget quality }
& \multicolumn{6}{c}{Model Utility (\%, $\uparrow$)} \\
\cmidrule(lr){3-4}
\cmidrule(l){5-10}
& &
\multirow{2}{*}{\shortstack{Min-K\%++\\ ($\rightarrow 0.5$)}}
& \multirow{2}{*}{\shortstack{RelBLEU\\(\%) ($\downarrow$)}}
& \multicolumn{2}{c}{RTLCoder}
& \multicolumn{2}{c}{VerilogEval}
& \multicolumn{2}{c}{RTLLM} \\
\cmidrule(lr){5-6}
\cmidrule(lr){7-8}
\cmidrule(lr){9-10}
& & & &
Compile@1 & Compile@5 &
Pass@1 & Pass@5 &
Pass@1 & Pass@5 \\
\midrule

\multirow{3}{*}{\shortstack[l]{DeepSeek-Coder}}
& \DesignName{} (5\%)        & 0.50 & $25.1 \pm 1.4$ & $54.0 \pm 2.3$ & $69.1 \pm 1.7$ & $15.7 \pm 1.3$ & $23.4 \pm 2.5$ & $37.2 \pm 2.5$ & $47.1 \pm 2.4$ \\
& \DesignName{} (10\%)       & 0.52 & $21.1 \pm 0.2$ & $53.3 \pm 2.0$ &  $69.7 \pm 4.2$ & $15.7 \pm 1.3$ & $24.4 \pm 1.1$ & $31.0 \pm 3.0$ & $46.2 \pm 2.3$  \\
& Retrained (10\%) & 0.49 & $19.4 \pm 1.3$ & $55.0 \pm 2.4$ & $70.0 \pm 1.1$ & $15.0 \pm 2.6$ & $22.4 \pm 1.6$ & $30.2 \pm 4.0$ & $45.7 \pm 1.3$ \\
\midrule

\multirow{3}{*}{\shortstack[l]{Qwen2.5-Coder}}
& \DesignName{} (5\%)        & 0.51 & $35.4 \pm 1.1$ & $50.3 \pm 1.6$ & $64.3 \pm 3.5$ & $15.9 \pm 1.6$ & $27.6 \pm 2.1$ & $29.8 \pm 1.3$ & $39.4 \pm 2.6$ \\
& \DesignName{} (10\%)       & 0.52 & $24.7 \pm 1.2$ & $47.0 \pm 2.7$ & $66.5 \pm 0.7$ & $14.4 \pm 1.8$ & $26.7 \pm 1.3$ & $27.1 \pm 8.1$ & $38.7 \pm 1.6$ \\
& Retrained (10\%) & 0.50 & $25.0 \pm 0.9$ & $47.3 \pm 3.2$ & $66.3 \pm 0.6$ & $15.4 \pm 2.4$ & $26.1 \pm 0.9$ & $30.2 \pm 6.9$ & $41.0 \pm 1.3$ \\
\midrule

\multirow{3}{*}{CodeLlama}
& \DesignName{} (5\%)        & 0.49 & $29.5 \pm 2.6$ & $42.0 \pm 3.0$ & $64.3 \pm 2.5$ & $14.9 \pm 1.9$ & $25.3 \pm 0.9$ & $24.0 \pm 3.5$ & $35.1 \pm 1.3$ \\
& \DesignName{} (10\%)       & 0.49 & $20.6 \pm 1.9$ & $36.6 \pm 3.5$ & $52.3 \pm 2.0$ & $13.5 \pm 1.6$ & $24.6 \pm 1.3$ & $17.2 \pm 2.6$ & $29.6 \pm 2.3$  \\
& Retrained (10\%) & 0.49 & $24.1 \pm 1.9$ & $44.0 \pm 3.2$ & $63.6 \pm 2.5$ & $15.4 \pm 1.6$ & $27.2 \pm 0.9$ & $24.9 \pm 4.6$ & $36.5 \pm 2.3$ \\
% \midrule

% \multirow{3}{*}{Starcoder2}
% & TrustRTL (5\%)        & -- & -- & -- & -- & -- & -- & -- & -- \\
% & TrustRTL (10\%)       & -- & -- & -- & -- & -- & -- & -- & -- \\
% & Retrained (10\%) & -- & -- & -- & -- & -- & -- & -- & -- \\

\bottomrule
\end{tabular}
}

\vskip -5pt
\end{table*}

\begin{table}[!t]
\centering
\caption{Synth@1 (\%) under the 10\% forget ratio.}
\label{tab:synth}
\vspace{-8pt}
{
\setlength{\tabcolsep}{5pt}
\renewcommand{\arraystretch}{0.8}
\begin{tabular}{@{}lcccc@{}}
\toprule
\multirow{2}{*}{Model}
& \multicolumn{2}{c}{RTLCoder}
& \multicolumn{2}{c}{RTLLM} \\
\cmidrule(lr){2-3}
\cmidrule(l){4-5}
& \DesignName & Retrained & \DesignName & Retrained \\
\midrule
DeepSeek-Coder & 50.9 & 53.0 & 71.8 & 74.4 \\
Qwen2.5-Coder  & 42.5 & 44.3 & 63.9 & 66.7 \\
CodeLlama      & 35.2 & 41.6 & 57.9 & 63.4 \\
\bottomrule
\end{tabular}
}
\vskip -5pt
\end{table}

\subsection{Evaluation Results}

\subsubsection{Unlearning Performance: Model Utility vs. Forget Quality}
Fig.~\ref{fig:result_fig} compares the trade-off between forget quality and model utility across different model backbones and unlearning methods. 
We use normalized Min-K\%++ to measure forget quality and Compile@1 to quantify downstream RTL-generation utility, as these metrics directly capture the balance between eliminating memorized knowledge and preserving code-generation capability. 
Higher values are desirable for both metrics. 
Across all model families and forget ratios, \textbf{\DesignName{} consistently lies on or near the Pareto frontier}, achieving superior forget quality while retaining substantially higher compilability than competing methods. 
In contrast, FLAT and PROD exhibit pronounced utility degradation, reflecting their mismatch with instruction-level RTL unlearning. 
FLAT's template-based objective tends to overgeneralize refusal behavior beyond the forget set, whereas PROD's token-zeroing strategy indiscriminately suppresses both design-specific semantics and reusable HDL structures, degrading RTL generation performance.
Functional tests show the same trend. 
For DeepSeek-Coder at the 10\% forget ratio, 
\DesignName{} achieves a Pass@1 of 15.7\% on VerilogEval and 31.0\% on RTLLM, compared with 11.5\%/19.3\% for GA, 10.9\%/17.5\% for SimNPO, 3.9\%/7.6\% for NPO, and 0\%/0\% for FLAT and PROD.

Table~\ref{tab:result} shows a comprehensive evaluation of \DesignName. 
As a gold-standard reference, we additionally include \textbf{retain-only retraining} under the 10\% forget setting, where the model is retrained from the same base checkpoint using only the retained data.
Min-K\%++ and RelBLEU quantify residual memorization from the perspectives of membership inference and semantic similarity, respectively, while Compile@$k$ and Pass@$k$ evaluate syntactic correctness and functional correctness. 
Across all model families, \DesignName{} consistently reduces both membership signals and semantic similarity while largely preserving compilation and simulation pass rates.
These results show that \DesignName{} removes target memorization without sacrificing the model's ability to generate correct and functional RTL code, rather than achieving forgetting via indiscriminate degradation of generation quality.
Table~\ref{tab:synth} reports Synth@1 at the 10\% forget ratio: \DesignName{} stays within 3 points of retraining on DeepSeek-Coder and Qwen2.5-Coder.
In the extraction test on DeepSeek-Coder (10\%), the exact reproduction rate drops from 59.4\% for the fine-tuned model to 0\% for \DesignName{}, versus 2.0\% for retraining.
% CodeLlama shows the largest utility drop at 10\%: it has the lowest initial RTL utility (Table~\ref{tab:baseline}), and its failed generations contain more port mismatches and unresolved signals, which mainly affect RTLCoder and RTLLM, where complete modules must be generated.
The gap to retraining is largest for CodeLlama at the 10\% forget ratio, and it is concentrated on RTLCoder and RTLLM rather than VerilogEval. 
We attribute this to degraded interface consistency: its failed generations show more port mismatches and unresolved signals, errors that arise when a complete module must be generated, whereas VerilogEval supplies the module header. 
Since CodeLlama also starts from the lowest RTL utility (Table~\ref{tab:baseline}), its interface knowledge appears less robust to larger forget sets.

\begin{figure}[!t]
  \centering
\includegraphics[width=1.0\columnwidth]{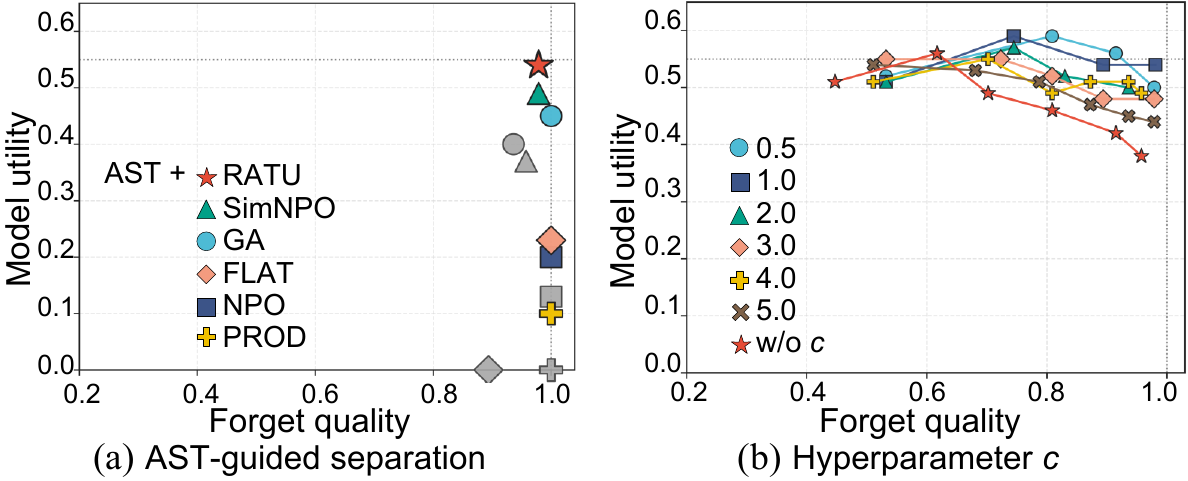}
\vskip -9pt
\caption{Ablation results on (a) applying AST-guided scaffold-semantics separation to RATU and baseline methods (gray markers denote baselines without AST guidance), and (b) varying the Huber transition point $c$ in RATU. Each curve traces training progression (left to right).
}
\label{fig:ablation1}
\vskip -12pt
\end{figure}

\subsubsection{Ablation Study}
We conduct component ablations and hyperparameter sensitivity analyses under the 10\% forget setting.
% for an example. 
Specifically, we evaluate the contribution of the proposed AST-guided scaffold-semantics separation and assess RATU's sensitivity to the Huber transition point $c$ and the sample-floor quantile $q$.

\noindent\textbf{(i) Effect of AST-guided Scaffold-Semantics Separation.}
Fig.~\ref{fig:ablation1}(a) augments each baseline with the proposed AST-guided scaffold-semantics separation.
Compared with their original counterparts, the AST-enhanced variants consistently achieve a better trade-off between forget quality and model utility, showing that excluding reusable RTL scaffolds reduces unnecessary utility degradation during unlearning.
However, masking alone cannot compensate for overly aggressive forgetting objectives: AST-enhanced GA, NPO, FLAT, and PROD still suffer substantial utility loss. 
In contrast, AST+RATU achieves the highest utility while maintaining competitive forget quality, indicating that hardware-aware token localization and residual-aware forgetting are complementary and jointly necessary.

\begin{figure}[!t]
  \centering
\includegraphics[width=1.0\columnwidth]{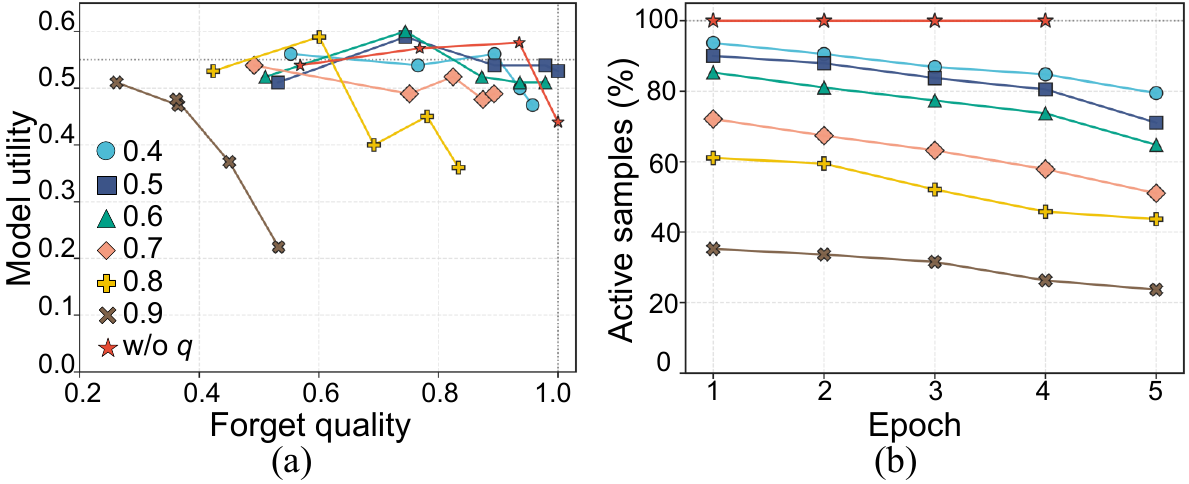}
\vskip -9pt
\caption{Sensitivity to the residual-influence floor quantile $q$ in RATU:
(a) Unlearning performance trajectories for different values of $q$.
(b) Fraction of forget samples that remain active, i.e., receive nonzero forgetting weights.
}
\label{fig:ablation2}
\vskip -12pt
\end{figure}

\noindent\textbf{(ii) Sensitivity to the Huber Transition Point.}
Fig.~\ref{fig:ablation1}(b) evaluates the Huber transition point $(c\in\{0.5,1,2,3,4,5\})$ together with an uncapped variant (\emph{w/o $c$}). In RATU, smaller values of $c$ impose tighter bounds on large-residual tokens, whereas larger values progressively relax the gradient constraint.
Among all settings, $c=1$ offers the best trade-off between forgetting and utility preservation. 
A smaller value ($c=0.5$) yields overly conservative forgetting, while larger values ($c>1$) consistently cause greater utility degradation in later training stages as high-residual tokens dominate parameter updates. 
The uncapped variant shows the most severe utility collapse, confirming that bounded token-level forgetting is critical to prevent destructive updates.

\noindent\textbf{(iii) Sensitivity to the Sample-Floor Quantile.}
Fig.~\ref{fig:ablation2} studies the effect of the sample-floor quantile $q$, which controls the selectivity of RATU's forgetting updates. 
As shown in Fig.~\ref{fig:ablation2}(b), the proportion of active samples decreases throughout training for every finite $q$, indicating that the sample floor progressively excludes examples that have already been sufficiently forgotten.
Fig.~\ref{fig:ablation2}(a) further shows that moderate quantiles ($q\in[0.4,0.6]$) consistently achieve the best balance between forget quality and utility.
In contrast, excessively large values repeatedly concentrate updates on a small set of difficult examples, resulting in unstable optimization and pronounced utility degradation. Conversely, disabling the sample floor keeps all samples active throughout training, allowing unnecessary forgetting updates to accumulate and similarly degrading utility in the later stages.

\section{Conclusion}
\label{sec:conv}

We present \DesignName{}, a domain-specific LLM unlearning framework for RTL
code generation. It selectively removes the influence of designated
fine-tuning records while largely preserving the syntactic validity and
functional correctness of generated RTL. Extensive experiments across
multiple code LLMs and baseline methods show that \DesignName{} achieves a
better trade-off between forget quality and model utility than existing
unlearning methods, approaching retain-only retraining. Our evaluation is
limited to proxy forget sets, leaving validation of trustworthiness on real
proprietary or unsafe RTL to future work.

\bibliographystyle{IEEEtran}
\bibliography{biography}

\end{document}